\documentclass[pdflatex,sn-mathphys-num]{sn-jnl}

\usepackage{graphicx}%
\usepackage{multirow}%
\usepackage{amsmath,amssymb,amsfonts}%
\usepackage{amsthm}%
\usepackage{mathrsfs}%
\usepackage[title]{appendix}%
\usepackage{xcolor}%
\usepackage{textcomp}%
\usepackage{manyfoot}%
\usepackage{booktabs}%
\usepackage{array}
\usepackage{algorithm}%
\usepackage{algorithmicx}%
\usepackage{algpseudocode}%
\usepackage{listings}%

\theoremstyle{thmstyleone}%
\theoremstyle{thmstyletwo}%

\theoremstyle{thmstylethree}%

\begin{document}

\title[Article Title]{From Sparse and Missing Labels to Expert-Validated 3D Tumor Masks: An Iterative Semi-Automated Framework for CT}


\author[1]{\fnm{Venkata Narayana} \sur{Bommanaboina}}
\email{venkata.narayana.bommanaboina@ut.ee}

\author*[1]{\fnm{Syed Qasim} \sur{Gilani}}
\email{gilani@ut.ee}

\author[1,2,3]{\fnm{Dmytro} \sur{Fishman}}
\email{dmytro.fishman@ut.ee}


\affil*[1]{
    \orgname{University of Tartu},
    \orgaddress{
        \city{Tartu},
        \country{Estonia}
    }
}

\affil[2]{
    \orgname{STACC},
    \orgaddress{
        \city{Tartu},
        \country{Estonia}
    }
}

\affil[3]{
    \orgname{Better Medicine},
    \orgaddress{
        \city{Tartu},
        \country{Estonia}
    }
}


\abstract{Accurate 3D tumor annotations are essential for training deep learning models for medical image segmentation. However, creating these annotations manually is time-consuming and requires radiology expertise. Many publicly available CT datasets also contain only weak annotations, such as lesion markings on key slices, or no lesion labels at all. To address this challenge, we propose a semi-automated human-in-the-loop framework that generates expert-validated 3D tumor annotations with minimal radiologist involvement. To the best of our knowledge, our framework is among the first to address both weakly annotated and completely unlabeled CT datasets within a single annotation pipeline. For weakly annotated datasets, nnInteractive converts 2D lesion markings into initial 3D pseudo-labels. For unlabeled datasets, organ-specific nnU-Net models generate pseudo-labels automatically. Unlike existing approaches that require repeated manual corrections, our framework only requires radiologists to accept or reject the generated annotations. Accepted cases are added to the training dataset to improve the segmentation model, while rejected cases are revisited in later iterations using the updated model.

The framework was evaluated on DeepLesion and PanTS, generating 1,014 expert-validated 3D annotations with recorded average review times below one minute per case. Retraining with validated PanTS annotations improved kidney tumor segmentation and downstream performance across both evaluated test sets. However, DeepLesion-derived annotations did not consistently improve liver and pancreas segmentation, highlighting the importance of dataset compatibility. Overall, our framework demonstrates that interactive AI can efficiently generate expert-validated 3D tumor annotations from weakly annotated and unlabeled CT datasets while reducing radiologist effort.}


\maketitle

\section{Introduction}\label{sec1}

Cancer remains the second leading cause of death worldwide, responsible for approximately 10 million deaths in 2024. Among continents, Europe reports the second highest cancer burden after Asia, with 4.32 million new cases and 1.95 million deaths recorded in 2024 \cite{CancerStatistics2022}. Early detection and appropriate treatment have been shown to substantially reduce cancer mortality \cite{WHOCancerFactSheet}, as cancers diagnosed at earlier stages are associated with higher survival rates and a lower financial burden on patients and healthcare systems \cite{WHOCancerFactSheet}. 

Medical imaging modalities such as computed tomography (CT), magnetic resonance imaging (MRI), and positron emission tomography (PET) play a crucial role in cancer diagnosis by enabling the non-invasive detection of abnormalities \cite{Prince2015medical}. Accurate delineation of tumors facilitates quantitative assessment of tumor volume, lesion 
burden, disease progression, and treatment response 
\cite{Lambin2012radiomics, aerts2014radiomics}. However, manual tumor delineation is time-consuming and labor-intensive, particularly for 3D scans, where lesions often need to be outlined across numerous slices. This motivates the development of automated tumor segmentation methods.

Deep learning has become widely adopted in image analysis tasks due to its ability to automatically extract complex features from images \cite{LeCun2015DeepLearning, Krizhevsky2012ImageNet, Ren2015FasterRCNN, Long2015FCN}. In medical imaging, deep learning has demonstrated strong performance across various tasks, including classification, segmentation, detection, and disease quantification \cite{Litjens2017survey}. In particular, automated medical image segmentation reduces the effort required for lesion delineation while facilitating the quantitative assessment of clinically significant metrics such as tumor volume, lesion burden, growth rate, and treatment response \cite{Litjens2017survey, Lambin2012radiomics, aerts2014radiomics}. Despite achieving high accuracy in tasks such as brain tumor segmentation from MRI and lung lesion segmentation from CT scans, deep learning models for tumor segmentation continue to exhibit limited generalization \cite{Isensee2021nnUNet, Hesamian2019DeepLearning, wang2022unseendomainsurvey}.

Research indicates that these shortcomings occur because models may fit too closely to the unique characteristics of their training datasets rather than learning robust representations of lesions \cite{Zech2018PLoSMed, Wang2019NatureComm}. A major contributing factor is the limited availability of large public datasets with comprehensive 3D annotations, as most public datasets provide only sparse or no labels \cite{Wang2021NatureCommAnnot, Schaffer2024DataScarcity}. For example, the DeepLesion \cite{Yan2018DeepLesion} dataset offers only sparse slice level labels, underscoring the need for interactive and semi-automated methods capable of efficiently generating larger, more diverse annotated datasets \cite{MaierHein2018MedIA}.

The primary challenge is the cost associated with producing expert level segmentation labels \cite{Wang2021NatureCommAnnot, MaierHein2018MedIA}. High-quality annotation of medical images is generally performed by trained professionals, and the time required varies with the complexity of the anatomical region, image quality, and annotation guidelines. A large-scale study on annotation-efficient learning \cite{Wang2021NatureCommAnnot} found that annotating a single image can take anywhere from minutes to hours, depending on the region of interest and anatomical context. This constraint becomes particularly acute for 3D volumes, where slice-by-slice delineation is often required to produce volumetric masks suitable for training modern 3D segmentation models, which typically require thousands of labeled examples to achieve reliable performance \cite{Litjens2017survey}.

DeepLesion illustrates this difficulty well. Published by the U.S. National Institutes of Health, it is among the largest publicly available lesion datasets, containing over 32,000 CT images with lesion annotations derived from clinical bookmarks \cite{Yan2018DeepLesion}. However, its annotations consist primarily of 2D slice-level data, providing bounding boxes and the coordinates of each lesion's largest diameter on key axial slices rather than full 3D volumetric segmentations.  Similarly, another large-scale dataset, NLST, contains thousands of CT scans but does not provide voxel-level lesion segmentations \cite{NCI2017NLST}. More recently, CT-RATE, the first 3D medical imaging dataset that pairs images with textual reports, was introduced to enable learning from text supervision rather than volumetric masks \cite{Hamamci2026CT-RATE}. These examples illustrate a significant gap between dataset scale and the availability of dense 3D annotations. This limits its direct usability for training modern volumetric deep learning architectures.

Like DeepLesion \cite{Yan2018DeepLesion} and NLST \cite{NCI2017NLST}, many existing cancer datasets are similarly unsuitable for training robust and generalizable deep learning models, as they tend to be limited in size, diversity, or annotation completeness \cite{Litjens2017survey}.These limitations highlight the need for effective annotation methods to increase the availability of volumetric tumor annotations for abdominal cancers. A better approach is to minimize reliance on manual annotation through interactive human-in-the-loop methods, where weak labels or simple user inputs guide an AI model in generating 3D segmentation masks.

In this study, we introduce a semi-automated human-in-the-loop annotation pipeline for producing expert-validated 3D volumetric tumor annotations, as illustrated in Figure~\ref{fig:pipeline}. Our proposed method is designed for two practical scenarios: (a) when 2D lesion annotations are available only for key slices, and (b) when no annotations are available at all. For case (a), we generate initial 3D volumetric pseudo-labels using nnInteractive, providing the existing 2D annotations as interactive prompts \cite{nnInteractive2024}. For case (b), we use a strongly supervised nnU-Net model, trained on a selection of publicly available organ-specific datasets, to generate the initial segmentations \cite{Isensee2021nnUNet}. In both scenarios, a radiology expert validates the generated pseudo-labels, and accepted cases are reintegrated into the training cohort to support iterative model improvement. This framework combines interactive segmentation, strongly supervised segmentation, expert evaluation, and iterative retraining within a single, unified annotation workflow. Unlike prior methods such as MedSAM2 \cite{MedSAM2_2024}, our pipeline requires the radiology expert primarily to validate the generated pseudo-labels rather than manually correct each case.

The findings from the experiments indicate that the proposed framework is successful in both scenarios examined in this research, yielding a significant number of expert-validated annotations with minimal review time. In the recorded experiments, radiology experts took on average less than one minute to review each case. Overall, the results suggest that interactive AI effectively aids in the generation of curated 3D tumor annotations from weakly annotated and unlabeled CT data. However, the effectiveness of expert-validated pseudo-labels for supervised retraining is contingent upon the compatibility of the dataset.

Our main contributions are as follows:
\begin{itemize}
    \item We introduced a unified semi-automated annotation framework to generate expert-validated 3D segmentation masks from weakly annotated and unlabeled datasets. The generated 3D segmentation masks were iteratively refined and validated by the radiologist.
    \item We design a validation workflow in which a radiologist reviews and accepts or rejects candidate masks, enabling reliable, iterative dataset expansion with minimal manual effort.
    \item Radiologist review took on average 60 seconds per case, compared with 5 minutes for manual slice-by-slice annotation, a 5-fold reduction in annotation effort.
    \item We generated 1,014 expert-validated 3D segmentation masks for liver, pancreatic, and kidney tumors and assessed their impact on downstream segmentation performance by comparing models trained with and without their inclusion.
\end{itemize}

\section{Related Work}\label{sec2}

Building on the motivation outlined above, this section reviews prior work on deep learning–based medical image segmentation, methods for reducing annotation burden through interactive and human-in-the-loop approaches, and the gap that motivates our proposed framework.

\subsection{Deep Learning and Generalization in Medical Image Segmentation}

Medical image segmentation has been substantially advanced by deep learning. Earlier approaches, including atlas-based registration and deformable models, provided partial automation but often required task-specific design and manual correction \cite{Cabezas2011AtlasReview, Iglesias2015MultiAtlasSurvey}. The introduction of U-Net enabled end-to-end biomedical image segmentation from annotated data \cite{ronneberger2015unet}, while 3D U-Net extended this idea to volumetric CT and MRI data by exploiting spatial context across slices \cite{cicek20163dunet}. More recently, nnU-Net demonstrated that a self-configuring pipeline could achieve state-of-the-art results across diverse segmentation benchmarks \cite{Isensee2021nnUNet}.

Despite these advances, supervised segmentation models remain strongly dependent on high-quality annotated data and often generalize poorly across institutions, scanners, imaging protocols, and annotation standards \cite{Zech2018PLoSMed, Guan2022}. This domain shift is especially relevant for tumor segmentation, where differences in image resolution, contrast phase, patient population, and labeling conventions can reduce external performance \cite{wang2022unseendomainsurvey, Guan2022}. Improving robustness therefore requires not only effective model architectures but also diverse training data that better represents clinical variability. However, large public CT datasets often lack dense 3D tumor masks, providing only key-slice bounding boxes or entirely unlabeled scans rather than full volumetric annotations \cite{Yan2018DeepLesion, NCI2017NLST}. This gap between dataset scale and annotation completeness has motivated weakly supervised, semi-supervised, and annotation-efficient learning strategies \cite{Wang2021NatureCommAnnot, Tajbakhsh2021AnnotationEfficient}.

\subsection{Interactive Segmentation and Human-in-the-Loop Annotation}

Interactive segmentation reduces the annotation effort by allowing users to guide or refine model predictions using sparse inputs such as clicks, scribbles, or bounding boxes, instead of manually delineating complete masks \cite{marinov2024interactivesegreview}. Early deep interactive methods such as DeepIGeoS \cite{Wang_2019Deepinteractive} used user interactions together with convolutional neural networks to refine segmentation outputs without retraining the model for every correction. However, many earlier methods still required image-specific adaptation or additional optimization, which can limit their use in large annotation workflows \cite{marinov2024interactivesegreview}.

Recent prompt-based foundation models have renewed interest in interactive medical image segmentation. SAM\cite{kirillov2023SAM} introduced a general prompt-based segmentation paradigm for natural images, and MedSAM adapted this idea to medical image segmentation\cite{Ma_2024MedSAM}. MedSAM2 further extended prompt-based segmentation to 3D lesion annotation by propagating sparse 2D prompts across volumetric scans and refining the result through a human-in-the-loop process \cite{MedSAM2_2024}. This approach reduced annotation time from approximately 525.9 seconds per lesion for manual annotation to 74.3 seconds after iterative model improvement and enabled the creation of around 5,000 volumetric CT lesion annotations from DeepLesion \cite{MedSAM2_2024}. Similarly, SMART Annotator used pretrained tumor-specific segmentation models followed by expert review and refinement to generate voxel-level tumor annotations at scale \cite{chen2025scaling}. However, such workflows still require substantial expert involvement, including repeated correction or review, which can remain a bottleneck when annotating large cohorts.

In parallel, nnInteractive \cite{nnInteractive2024} directly targets promptable 3D medical image segmentation and supports multiple interaction types, including points, scribbles, and bounding boxes, to generate volumetric outputs from intuitive 2D prompts \cite{nnInteractive2024}. Overall, prior work shows that interactive and human-in-the-loop segmentation can reduce annotation burden, but there remains a need for structured workflows that convert weak slice-level supervision or unlabeled CT scans into expert-validated 3D masks suitable for supervised model training. This motivates the semi-automated annotation framework proposed in this work, where initial pseudo-labels are generated from sparse prompts or organ-specific segmentation models, reviewed by radiology experts, and iteratively incorporated into model retraining.

\section{Methodology}\label{sec3}

This section describes the datasets and preprocessing, the proposed annotation pipeline, and the evaluation protocol. The pipeline generates expert-validated 3D tumor annotations from CT scans under two practical data conditions: (a). weakly annotated scans with key-slice lesion labels, and (b). scans with no lesion annotations.

\subsection{Datasets}
\label{datasets}

This study targets liver, pancreatic, and kidney cancers, for which large-scale public datasets with high-quality 3D tumor annotations are scarce. Liver cancer is among the most frequently diagnosed cancers worldwide, and pancreatic cancer has one of the highest mortality rates, making both priorities for early detection and treatment planning \cite{CancerStatistics2022}. Kidney tumors are included because they are assessed in the same abdominal CT context, allowing the pipeline to be evaluated across tumor types under comparable scan conditions.

We used publicly available abdominal CT datasets containing liver, pancreatic, and kidney tumors, each serving a distinct purpose within the proposed framework. Datasets with dense voxel-level annotations (Table~\ref{tab:dataset_summary}) were grouped by organ and used to train organ-specific nnU-Net models in a fully supervised manner, using the custom train--test splits reported in the table.

\begin{table}[t]
\centering
\caption{Summary of datasets used for supervised training and evaluation. Except for COALA, which was used only for training due to its limited size, each dataset was divided into custom training and test splits.}
\label{tab:dataset_summary}
\setlength{\tabcolsep}{1pt}
\small
\begin{tabular}{llccc}
\hline
\textbf{Organ} & \textbf{Dataset} & \textbf{Train } & \textbf{Test } & \textbf{Total cases} \\
\hline
\multirow{5}{*}{\textbf{Liver}}
 & LiTS \cite{Bilic2023LiTS} & 115 & 16 & 131 \\
 & MSD Liver \cite{Antonelli2022MSD} & 114 & 16 & 130 \\
 & CRLM \cite{Simpson2024CRLM} & 178 & 19 & 197 \\
 & HCC-TACE-Seg \cite{Moawad2023HCCTACESeg} & 65 & 8 & 73 \\
 & COALA \cite{Bereska2024COALA} & 10 & 0 & 10 \\
\hline
\multirow{3}{*}{\textbf{Pancreas}}
 & MSD Pancreas \cite{Antonelli2022MSD} & 260 & 21 & 281 \\
 & QUBIQ21 \cite{Li2024QUBIQ} & 11 & 11 & 22 \\
 & PanTS \cite{Li2025PanTS} & 881 & 50 & 931 \\
\hline
\textbf{Kidney} & KiTS23 \cite{heller2023kits21} & 467 & 22 & 489 \\
\hline
\end{tabular}
\end{table}

DeepLesion \cite{Yan2018DeepLesion} provides only sparse key-slice lesion measurements rather than dense 3D masks. We used its liver and pancreas lesion subsets to evaluate whether such slice-level labels can be converted into expert-validated volumetric pseudo-labels, with nnInteractive \cite{nnInteractive2024} generating pseudo-masks from the key-slice measurements for subsequent training.

PanTS \cite{Li2025PanTS} was used in two roles. Its subset with voxel-level pancreatic tumor annotations was included in supervised pancreas training (Table~\ref{tab:dataset_summary}). The remaining scans, which lack kidney tumor labels, were used in the unlabeled-data setting. On these scans, we assessed whether an nnU-Net model trained on KiTS23\cite{heller2023kits21} could generate kidney tumor pseudo-labels that are validated and progressively improved through the proposed human-in-the-loop workflow.

\subsection{Data Preprocessing}
\label{preprocessing}
We harmonized the collected datasets prior to model training and inference, as they differed in format, coordinate convention, and file organization. DeepLesion \cite{Yan2018DeepLesion} required additional preprocessing because it is distributed as 2D 16-bit PNG slices rather than volumetric scans. For each case, the slice range and voxel spacing were taken from the dataset metadata. The PNG slices were restored to signed CT intensities by subtracting the fixed offset of 32768, stacked into a 3D volume, and saved in NIfTI format. The key-slice lesion measurements were then used to draw a scribble on the annotated slice of each lesion, which served as the input prompt for nnInteractive to generate the initial 3D pseudo-labels.

\subsection{Proposed Human-in-the-loop Annotation Pipeline}
\label{pipeline}

\begin{figure*}[t] 
\centering 
\includegraphics[width=0.99\textwidth]{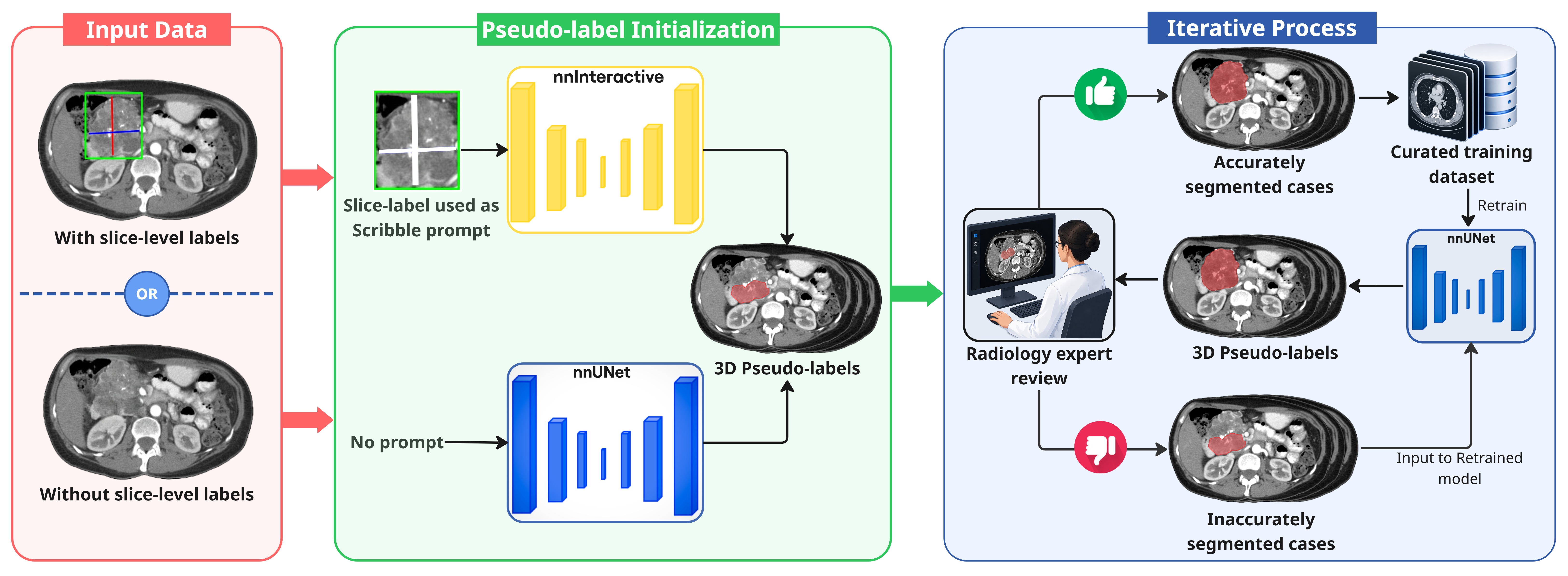} 
\caption{Overview of the proposed semi-automated human-in-the-loop annotation pipeline. For input CT scans, the initial 3D pseudo-labels are generated either \textbf{a.} by nnInteractive model using available sparse 2D slice-level lesion labels as interactive scribble prompts as input, or \textbf{b.} by an organ-specific trained nnU-Net when no slice-level labels are available, which are validated by radiologists. Accepted cases are combined with cohort of datasets to train a strongly supervised nnU-Net, which is then applied to previously inaccurate cases; radiologist re-review and dataset expansion are repeated iteratively} 
\label{fig:pipeline} 
\end{figure*}

The proposed pipeline generates 3D tumor annotations through four stages: initial pseudo-label generation, expert validation, dataset expansion, and iterative model refinement. In the weakly annotated setting, sparse lesion labels are used as prompts for nnInteractive to generate 3D masks. When slice-level lesion annotations are not available, an organ-specific nnU-Net model is used to generate initial pseudo-labels automatically. In both settings, the generated pseudo-labels are reviewed by a radiology expert, and accepted cases are incorporated into the training set for iterative model refinement. An overview of the workflow is shown in Figure~\ref{fig:pipeline}.

\subsubsection{Prompt-guided initialization from weak slice-level labels}

When sparse slice-level lesion annotations are available, as in DeepLesion, these annotations are used as input prompts for the nnInteractive model \cite{nnInteractive2024}. The scribble prompt indicates the approximate lesion location on a key axial slice, and nnInteractive model generates a corresponding 3D volumetric segmentation. This converts weak slice-level supervision into a dense pseudo-label without requiring manual slice-by-slice delineation. The generated mask is not treated as ground truth directly; instead, it is forwarded for expert review.

\subsubsection{Automatic initialization for unlabeled scans}

When no slice-level lesion labels are available, initial pseudo-labels are generated using an organ-specific nnU-Net model \cite{Isensee2021nnUNet}. The nnU-Net models are trained on the supervised cohorts described in Table~\ref{tab:dataset_summary}. For example, the kidney-specific model is trained using KiTS23 and then applied to unlabeled PanTS scans to generate candidate kidney tumor segmentations. These predictions serve as initial pseudo-labels and are subsequently reviewed by a radiology expert.

\subsubsection{Expert validation and iterative retraining}

All generated pseudo-labels are reviewed by a radiology expert and classified as either accurate or inaccurate. Accurate cases are treated as expert-validated annotations and added to the curated training set. Inaccurate cases are not discarded; instead, they are retained and revisited in subsequent iterations.

After each validation round, expert-validated cases are combined with the original organ-specific training cohort, and nnU-Net is retrained using the expanded dataset. The updated model is then applied to cases previously marked as inaccurate, as well as newly available unlabeled cases. This creates an iterative annotation loop in which expert validation improves the training data, and the improved model generates higher-quality pseudo-labels in subsequent rounds. The goal is to progressively increase the number of expert-validated 3D annotations while minimizing the need for full manual volumetric delineation.

\subsection{Evaluation Protocol}

The proposed pipeline was evaluated from three perspectives: segmentation quality, annotation efficiency, and iterative improvement.

\subsubsection{Segmentation quality}

Segmentation quality was assessed differently in the two experimental settings, depending on the availability of reference masks. DeepLesion\cite{Yan2018DeepLesion} provides only key-slice lesion measurements, which lacks voxel-level ground-truth masks and overlap-based metrics could not be computed. Segmentation quality was therefore assessed solely through validation by radiology experts. A pseudo-label was accepted only if the expert judged the tumor boundary to be sufficiently accurate for inclusion in the curated dataset.
For PanTS\cite{Li2025PanTS} the expert validation was applied in the same manner. In addition, for PanTS cases with corresponding reference annotations from AbdomenAtlas 2.0 \cite{chen2025scaling}, segmentation quality was measured quantitatively using the Dice similarity coefficient (DSC) and Intersection over Union (IoU), which assess the spatial overlap between predicted pseudo-labels and reference masks. Let $P$ denote the predicted mask and $G$ the reference mask. DSC and IoU are defined as:

\begin{equation}
DSC = \frac{2|P \cap G|}{|P| + |G|}
\label{eqtn:dice}
\end{equation}

\begin{equation}
IoU = \frac{|P \cap G|}{|P \cup G|}
\label{eqtn:iou}
\end{equation}

\subsubsection{Annotation efficiency}

Annotation efficiency was measured by recording the time required for expert review. Instead of manually delineating each lesion slice by slice, the expert reviewed model-generated pseudo-labels using visual summaries of the predicted 3D masks. The average review time per case was used as an indicator of the reduction in expert effort achieved by the proposed workflow.

\subsubsection{Iterative improvement}

Iterative improvement was assessed by tracking the number and proportion of pseudo-labels accepted across successive annotation rounds. In addition, when ground-truth labels were available, the performance of the baseline model was compared with the retrained model after incorporating expert-validated pseudo-labels. This evaluation was used to determine whether the accepted pseudo-labels improved downstream supervised segmentation performance.

\section{Experiments and Results}\label{sec4}

We evaluated the proposed framework in two stages. First, annotation-generation experiments assessed whether the pipeline could produce expert-validated 3D tumor masks from weakly annotated and unlabeled CT data. Second, downstream experiments assessed whether the resulting annotations improved supervised segmentation performance when added to the corresponding organ-specific training datasets.

\subsection{Experimental Setup}

Both settings followed the same iterative human-in-the-loop procedure. Initial pseudo-labels were generated and reviewed by a radiology expert. Accepted cases were added to the corresponding organ-specific training cohort, whereas rejected cases were retained for refinement. In each subsequent iteration, nnU-Net models retrained with the accepted cases were applied to the previously rejected scans, and the resulting pseudo-labels were re-evaluated by the expert.
In the weakly annotated setting, experiments were conducted separately on the liver and pancreas lesion subsets of DeepLesion \cite{Yan2018DeepLesion}. Initial pseudo-labels were generated by nnInteractive \cite{nnInteractive2024} from the key-slice scribble prompts described in Section~\ref{preprocessing}, and the procedure was run for four iterations per organ. In the unlabeled setting, a kidney-specific nnU-Net trained on KiTS23 \cite{heller2023kits21} was applied directly to the PanTS \cite{Li2025PanTS} volumes to generate initial kidney tumor pseudo-labels, and the procedure was run for two iterations.

To verify that the pseudo-labels produced by the pipeline provide practical benefit beyond expert acceptance, we conducted downstream evaluations. In each, segmentation models trained with and without the pipeline-derived annotations were compared on held-out test data.

\subsubsection{Downstream evaluation of DeepLesion-derived annotations}
For each organ (liver and pancreas), we examined whether adding the expert-validated DeepLesion annotations improves nnU-Net training in two cohort settings: (i) the corresponding MSD dataset alone (MSD Liver or MSD Pancreas), and (ii) all collected public datasets for that organ. Each cohort was used to train one model without and one model with the DeepLesion-derived annotations, so that each pair differs only in their inclusion. All models were evaluated on the held-out test splits defined in Table~\ref{tab:dataset_summary}.

\subsubsection{Downstream evaluation of PanTS-derived annotations}
For kidney tumor segmentation, we compared a baseline nnU-Net trained on KiTS23 alone with a model retrained on KiTS23 together with the accepted PanTS pseudo-labels. Both models were evaluated using DSC on the KiTS23 and AbdomenAtlas 2.0 test sets. To examine improvement across pipeline iterations, the two models were additionally compared on PanTS cases rejected in the first iteration but accepted in the second, assessing whether retraining on first-iteration validated cases improved segmentation of previously inaccurate cases.

\subsection{Results on DeepLesion}

\begin{figure*}[t]
    \centering
    \includegraphics[width=\textwidth]{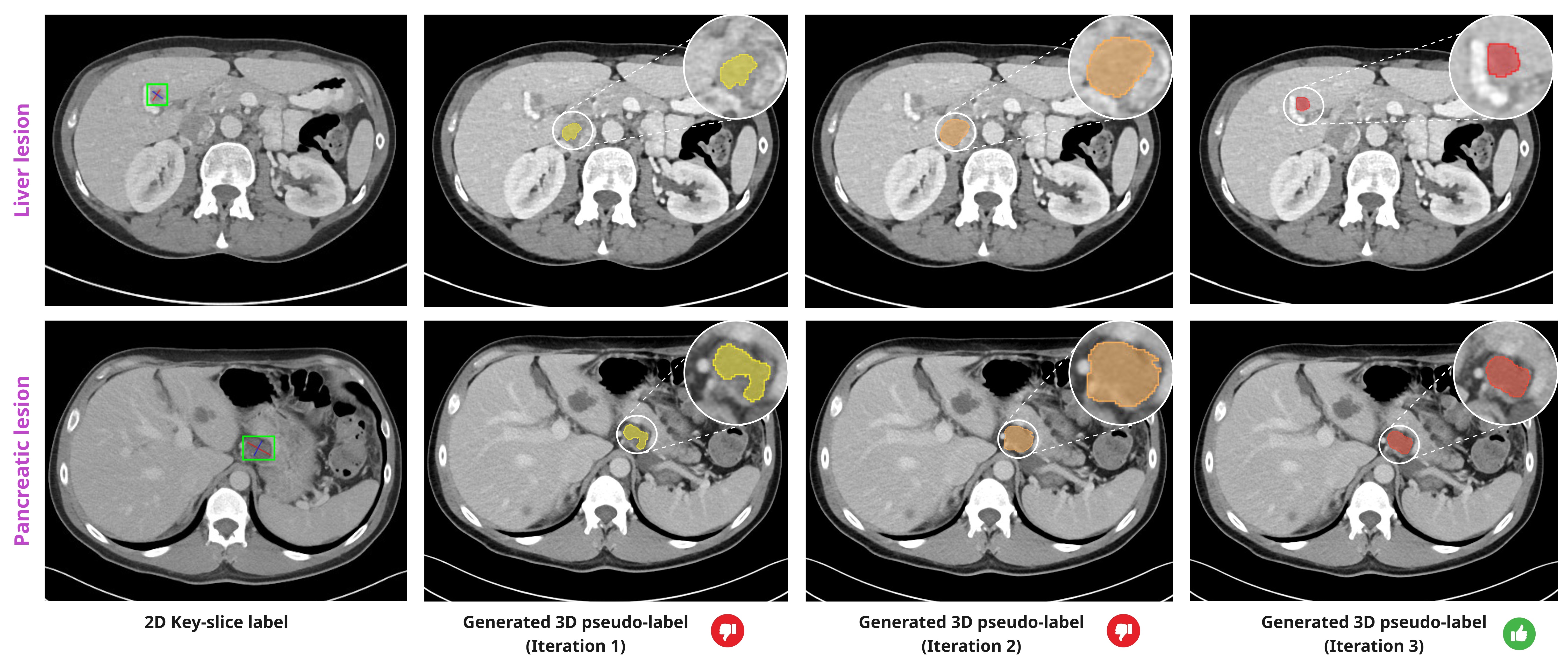}
    \caption{Qualitative examples of iterative pseudo-label generation for DeepLesion cases. The top row shows a liver lesion and the bottom row shows a pancreatic lesion. In each row, the first panel shows the input 2D key-slice label from DeepLesion, while the remaining panels show the generated 3D pseudo-labels across three iterations of the proposed pipeline. The first two pseudo-labels were judged as inaccurately segmented by the radiology expert, whereas the pseudo-label from Iteration 3 was judged as accurately segmented.}
    \label{fig:deeplesion_liver_pancreas_iterative}
\end{figure*}

Our pipeline evaluated the branch that uses sparse slice-level lesion labels as interactive prompts, generating 424 expert-validated liver lesion annotations and 177 expert-validated pancreas lesion annotations across four iterations on the DeepLesion dataset. Expert review time was recorded only for liver cases, at approximately 33 seconds per case on average. As shown in Tables~\ref{tab:deeplesion_liver} and~\ref{tab:deeplesion_pancreas} , the pipeline produced a substantial number of expert-validated annotations with limited review time per case. The acceptance rate differed across iterations, likely because the remaining cases in later rounds were more difficult to segment. However, our pipeline continued to yield accurately segmented cases, indicating that iterative refinement was beneficial for complex lesions. Figure~\ref{fig:deeplesion_liver_pancreas_iterative} shows a representative liver lesion case from the DeepLesion experiments, demonstrating how the generated 3D pseudo-label evolved through successive iterations. Pseudo-labels from the first two iterations were considered inaccurate, while the pseudo-label from the third iteration received approval from the radiology expert.

\begin{table}[t]
\centering
\caption{DeepLesion liver lesion results across four iterations. For each iteration, the table reports the number of reviewed cases, the number of accepted cases, and the average expert review time per case (in seconds).}
\label{tab:deeplesion_liver}
\small
\begin{tabular}{lccc}
\hline
\textbf{Iteration} & \textbf{Reviewed} & \textbf{Accepted} & \textbf{Avg. review time (s)} \\
\hline
Iter. 1 & 526 & 317 & 33.4 \\
Iter. 2 & 149 & 56  & 33.4 \\
Iter. 3 & 85  & 36  & 24.0 \\
Iter. 4 & 49  & 15  & 40.4 \\
\hline
\end{tabular}
\end{table}

\begin{table}[t]
\centering
\caption{DeepLesion pancreas lesion results across four iterations. For each iteration, the table reports the number of reviewed cases and the number of accepted cases.}
\label{tab:deeplesion_pancreas}
\small
\begin{tabular}{lcc}
\hline
\textbf{Iteration} & \textbf{Reviewed} & \textbf{Accepted} \\
\hline
Iter. 1 & 283 & 12  \\
Iter. 2 & 215 & 10  \\
Iter. 3 & 228 & 139 \\
Iter. 4 & 88  & 16  \\
\hline
\end{tabular}
\end{table}

In addition to assessing the quality of annotations and the efficiency of expert reviews, we investigated whether the expert-validated pseudo-labels produced by the proposed approach improve segmentation performance on subsequent tasks. Different nnU-Net models were trained on various combinations of publicly available datasets, with and without the expert-validated annotations. The trained models were then tested on the associated test splits as detailed in Table \ref{tab:dataset_summary} using DSC (Eq.\ref{eqtn:dice}). We also sought to determine whether integrating these validated pseudo-labels enhances generalization across datasets or whether their inclusion introduces variability that could adversely affect performance. The outcomes of experiments based on DeepLesion are summarized in Table \ref{tab:liver_model_comparison} and Table \ref{tab:pancreas_model_comparison} for the segmentation of liver and pancreas lesions, respectively.

\begin{table}[h!]
\centering
\caption{Comparison of liver lesion segmentation performance across different nnU-Net training data combinations. Values report Dice scores on the corresponding test sets.}
\label{tab:liver_model_comparison}
\small
\setlength{\tabcolsep}{4pt}
\begin{tabular}{lcccc}
\hline
\textbf{Model $\downarrow$}
 & \textbf{MSD Liver} & \textbf{LiTS} & \textbf{HCC} & \textbf{CRLM} \\
\hline
MSD Liver & \textbf{0.812} & \textbf{0.809} & 0.615 & 0.774 \\
MSD Liver w/ DL & 0.518 & 0.494 & 0.585 & 0.679 \\
All data w/o DL & 0.648 & \underline{0.701} & \underline{0.657} & \textbf{0.858} \\
All data w/ DL & \underline{0.686} & 0.618 & \textbf{0.666} & \underline{0.794} \\
\hline
\end{tabular}
\vspace{1mm}
\footnotesize{MSD = Medical Segmentation Decathlon; DL = DeepLesion; All data w/o DL = all training cohort datasets without DeepLesion; All data w/ DL = all training cohort datasets including DeepLesion.}
\end{table}

\begin{table}[h!]
\centering
\caption{Comparison of pancreas lesion segmentation performance across different nnU-Net training data combinations. Values report Dice scores on the corresponding test sets.}
\label{tab:pancreas_model_comparison}
\small
\setlength{\tabcolsep}{4pt}
\begin{tabular}{lccc}
\hline
\textbf{Model $\downarrow$}
 & \textbf{MSD Pancreas} & \textbf{QUBIQ} & \textbf{PanTS} \\
\hline

MSD Pancreas & 0.633 & 0.262 & 0.345 \\
MSD Pancreas w/ DL & 0.632 & 0.290 & 0.380 \\
All data w/o DL & \textbf{0.754} & \underline{0.401} & \textbf{0.434} \\
All data w/ DL & \underline{0.740} & \textbf{0.405} & \underline{0.416} \\
\hline
\end{tabular}
\end{table}

Table~\ref{tab:liver_model_comparison} shows that adding DeepLesion to the training set for liver segmentation did not consistently improve results across the evaluated test sets. Adding expert validated DeepLesion annotations improved performance on the HCC test sets but degraded performance on MSD liver, LiTS and CRLM. A similar trend was observed for pancreas lesion segmentation, as shown in Table~\ref{tab:pancreas_model_comparison}, with only a small gain observed on the QUBIQ dataset, while performance declined on the MSD Pancreas and PanTS test sets. This behavior can be explained by differences in slice count, spacing, thickness, and lesion area cropping between DeepLesion and the other datasets used to create the training set, which can result in a domain mismatch that negatively affects performance. In ideal settings, models would be trained and tested directly on the DeepLesion dataset with and without expert validated annotations generated using our proposed pipeline, but this was not possible due to the unavailability of 3D annotations for DeepLesion. Although adding DeepLesion to the training set did not yield a consistent gain in segmentation performance, considerable improvement was observed for PanTS, as discussed next.
\subsection{Results on PanTS}

Next, we evaluated the fully automatic branch of our proposed pipeline on the PanTS dataset, which lacked slice-level labels. Across two iterations, the pipeline generated 413 expert-validated kidney tumor annotations, with an average expert review time of approximately 36 seconds per case. This shows that the pipeline can generate validated 3D pseudo-labels efficiently even in the absence of sparse lesion labels.

Quantitative evaluation against AbdomenAtlas 2.0 annotations showed stable kidney segmentation performance across both iterations, with an average kidney Dice score of 0.94 and IoU of 0.89. Tumor segmentation was more challenging, with accepted cases achieving an average tumor Dice score of 0.71 in the first iteration and 0.64 in the second iteration, as shown in Table~\ref{tab:pants_quality}.

\begin{table}[t]
\centering
\caption{Average Dice scores of accepted PanTS pseudo-labels, evaluated against AbdomenAtlas 2.0 reference annotations for kidney and tumor segmentation in each pipeline iteration.}
\label{tab:pants_quality}
\begin{tabular}{ccccc}
\hline
\multirow{2}{*}{Iteration} & \multicolumn{2}{c}{Kidney} & \multicolumn{2}{c}{Tumor} \\
\cmidrule(lr){2-3} \cmidrule(lr){4-5}
& DSC & IoU & DSC & IoU \\
\hline
1 & 0.94 & 0.89 & 0.71 & 0.60 \\
2 & 0.94 & 0.89 & 0.64 & 0.53 \\
\hline
\end{tabular}
\end{table}

\begin{figure*}[h!]
    \centering
    \includegraphics[width=\textwidth]{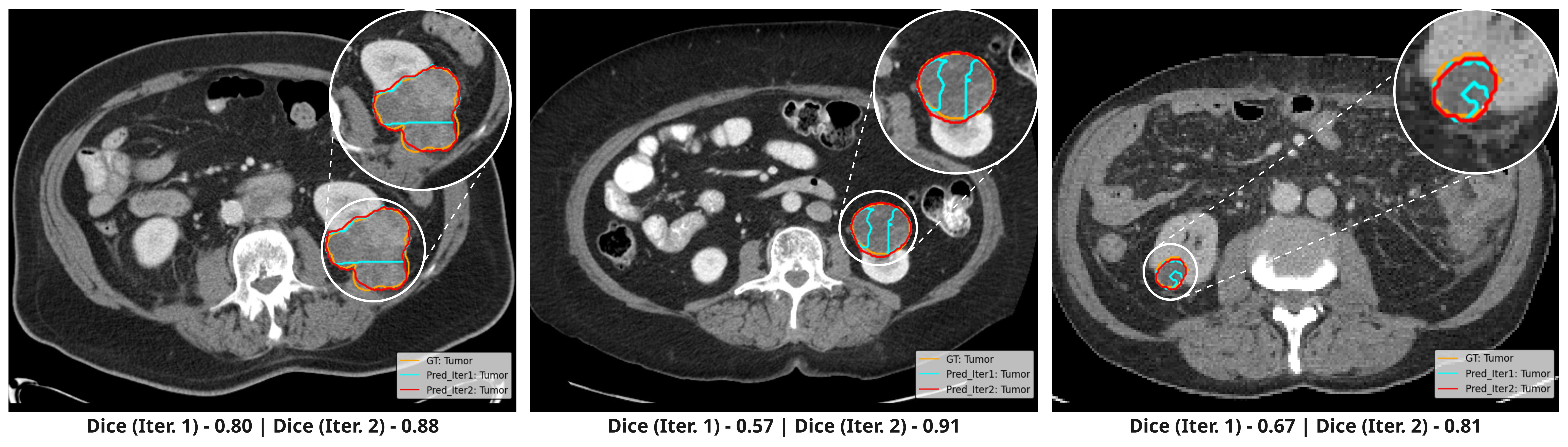}
    \caption{Illustrations of the improvement of predicted pseudo-label masks of PanTS dataset over iterations. The predicted pseudo-label masks generated by the proposed pipeline across iterations are overlaid on the CT images and compared with the corresponding ground truth labels from AbdomenAtlas~2.0 \cite{chen2025scaling}, along with their respective Dice scores in both iterations.}
    \label{fig:pants_iterative_results}
\end{figure*}

To assess iterative improvement, we compared a baseline KiTS-trained model with a retrained model on second-iteration cases previously flagged as inaccurately segmented. Retraining with expert-validated PanTS cases from the first iteration improved tumor Dice from 0.707 to 0.791 and cyst Dice from 0.299 to 0.660, as shown in Table~\ref{tab:pants_iterative}. Figure~\ref{fig:pants_iterative_results} illustrates this improvement in predicted pseudo-label masks across iterations, indicating that incorporating accepted pseudo-labels into retraining improved segmentation on difficult cases carried forward to later iterations.

\begin{table}[t]
\centering
\caption{Average Dice scores of the baseline (KiTS23 only) and retrained (KiTS23 with accepted PanTS pseudo-labels) nnU-Net models on PanTS cases rejected in the first iteration and accepted in the second, evaluated against AbdomenAtlas 2.0 reference annotations for kidney, tumor, and cyst.}
\label{tab:pants_iterative}
\setlength{\tabcolsep}{4pt}
\small
\begin{tabular}{lccc}
\hline
Model & Kidney DSC & Tumor DSC & Cyst DSC \\
\hline
KiTS23 w/o PanTS & 0.962 & 0.707 & 0.299 \\
KiTS23 w/ PanTS & 0.973 & 0.791 & 0.660 \\
\hline
\end{tabular}
\end{table}

We also evaluated whether expert-validated PanTS pseudo-labels improved downstream segmentation performance. The retrained model, trained on KiTS plus accepted PanTS annotations, improved tumor Dice on both test sets: from 0.768 to 0.802 on KiTS, and from 0.366 to 0.470 on AbdomenAtlas 2.0, as shown in Table~\ref{tab:pants_downstream}. Kidney segmentation showed smaller but consistent improvements on both test sets.

\begin{table}[t]
\centering
\caption{Downstream segmentation performance before and after adding expert-validated PanTS annotations. Values report average Dice scores.}
\label{tab:pants_downstream}
\begin{tabular}{lcccc}
\hline
\multirow{2}{*}{Model} & \multicolumn{2}{c}{KiTS} & \multicolumn{2}{c}{AbdomenAtlas 2.0} \\
\cmidrule(lr){2-3} \cmidrule(lr){4-5}
 & Kidney & Tumor & Kidney & Tumor \\
\hline
KiTS w/o PanTS & 0.956 & 0.768 & 0.857 & 0.366 \\
KiTS w/ PanTS & 0.960 & 0.802 & 0.860 & 0.470 \\
\hline
\end{tabular}
\end{table}

\section{Discussion}\label{sec5}

The results demonstrate that the proposed human-in-the-loop framework can generate expert-validated 3D tumor annotations from both weakly annotated and unlabeled CT data. Sparse key-slice annotations were sufficient to initialize volumetric segmentation in DeepLesion, while organ-specific nnU-Net models enabled annotation generation when no slice-level supervision was available. In both settings, expert validation and iterative retraining allowed additional cases to be incorporated into the curated training data. However, downstream experiments showed that expert validation does not necessarily guarantee that generated annotations will improve segmentation performance. PanTS-derived annotations improved kidney tumor segmentation after retraining, indicating that pseudo-labels can provide effective supervision when they are compatible with the target task and imaging distribution. In contrast, DeepLesion-derived annotations produced inconsistent changes in liver and pancreas segmentation performance. This finding highlights the importance of considering domain compatibility when combining pseudo-labeled data with existing supervised datasets.

The recorded review times indicate that model-generated masks can be validated with limited expert effort, shifting the expert's role from complete volumetric delineation to quality assessment and curation. Nevertheless, expert review remains necessary to prevent inaccurate pseudo-labels from entering the training set, particularly for difficult lesions and predictions generated in later iterations.

Several limitations should be acknowledged. Review time was not recorded for the DeepLesion pancreas experiments, preventing a complete comparison of annotation efficiency across lesion types. Dense 3D reference annotations were also unavailable for DeepLesion, which prevented direct evaluation on its original data distribution. Finally, the study was limited to liver, pancreas, and kidney tumors in abdominal CT. Further evaluation is therefore required to determine whether the framework generalizes to other anatomical regions and imaging settings. Overall, the study suggests that human-in-the-loop annotation is a practical strategy for expanding volumetric tumor datasets, but the downstream value of the generated annotations depends on both segmentation quality and compatibility with the intended training distribution.

\section{Conclusion}\label{sec6}

We presented a semi-automated human-in-the-loop framework for generating expert-validated 3D tumor annotations from CT data with limited manual delineation. The proposed pipeline supports both weakly annotated scans with sparse slice-level lesion labels and scans without slice-level lesion annotations by combining AI-based pseudo-label generation, radiology expert validation, and iterative model refinement.

The results show that weakly annotated and unlabeled CT data can be converted into curated volumetric tumor annotations through this workflow. Expert validation required less than one minute per case on average, supporting the practical feasibility of the approach for large-scale annotation. However, the downstream benefit of the generated pseudo-labels depended on dataset compatibility: PanTS-derived annotations improved kidney tumor segmentation, whereas DeepLesion-derived annotations did not consistently improve liver and pancreas lesion segmentation. These findings suggest that annotation-efficient pipelines should be evaluated not only by the number of accepted pseudo-labels they produce, but also by their impact on downstream segmentation performance.

\bmhead{Acknowledgements}
 We also acknowledge computational resources were provided by the High Performance Computing Cluster at the University of Tartu. We also want to thank Better Medicine and Tartu University Hospital for their support.

\bmhead{Funding}
This work was supported by the European Union and the 
Estonian Research Council under the Mobilitas 3.0 programme (grant number MOB3JD1312).

\bmhead{Author contributions}

Venkata Narayana Bommanaboina: Conceptualization, 
Methodology, Investigation, Evaluation.
Syed Qasim Gilani: Writing -- Review \& Editing.
Dmytro Fishman: Conceptualization, Supervision.

\bibliography{sn-bibliography} 


\begin{thebibliography}{42}
\ifx \bisbn   \undefined \def \bisbn  #1{ISBN #1}\fi
\ifx \binits  \undefined \def \binits#1{#1}\fi
\ifx \bauthor  \undefined \def \bauthor#1{#1}\fi
\ifx \batitle  \undefined \def \batitle#1{#1}\fi
\ifx \bjtitle  \undefined \def \bjtitle#1{#1}\fi
\ifx \bvolume  \undefined \def \bvolume#1{\textbf{#1}}\fi
\ifx \byear  \undefined \def \byear#1{#1}\fi
\ifx \bissue  \undefined \def \bissue#1{#1}\fi
\ifx \bfpage  \undefined \def \bfpage#1{#1}\fi
\ifx \blpage  \undefined \def \blpage #1{#1}\fi
\ifx \burl  \undefined \def \burl#1{\textsf{#1}}\fi
\ifx \doiurl  \undefined \def \doiurl#1{\url{https://doi.org/#1}}\fi
\ifx \betal  \undefined \def \betal{\textit{et al.}}\fi
\ifx \binstitute  \undefined \def \binstitute#1{#1}\fi
\ifx \binstitutionaled  \undefined \def \binstitutionaled#1{#1}\fi
\ifx \bctitle  \undefined \def \bctitle#1{#1}\fi
\ifx \beditor  \undefined \def \beditor#1{#1}\fi
\ifx \bpublisher  \undefined \def \bpublisher#1{#1}\fi
\ifx \bbtitle  \undefined \def \bbtitle#1{#1}\fi
\ifx \bedition  \undefined \def \bedition#1{#1}\fi
\ifx \bseriesno  \undefined \def \bseriesno#1{#1}\fi
\ifx \blocation  \undefined \def \blocation#1{#1}\fi
\ifx \bsertitle  \undefined \def \bsertitle#1{#1}\fi
\ifx \bsnm \undefined \def \bsnm#1{#1}\fi
\ifx \bsuffix \undefined \def \bsuffix#1{#1}\fi
\ifx \bparticle \undefined \def \bparticle#1{#1}\fi
\ifx \barticle \undefined \def \barticle#1{#1}\fi
\bibcommenthead
\ifx \bconfdate \undefined \def \bconfdate #1{#1}\fi
\ifx \botherref \undefined \def \botherref #1{#1}\fi
\ifx \url \undefined \def \url#1{\textsf{#1}}\fi
\ifx \bchapter \undefined \def \bchapter#1{#1}\fi
\ifx \bbook \undefined \def \bbook#1{#1}\fi
\ifx \bcomment \undefined \def \bcomment#1{#1}\fi
\ifx \oauthor \undefined \def \oauthor#1{#1}\fi
\ifx \citeauthoryear \undefined \def \citeauthoryear#1{#1}\fi
\ifx \endbibitem  \undefined \def \endbibitem {}\fi
\ifx \bconflocation  \undefined \def \bconflocation#1{#1}\fi
\ifx \arxivurl  \undefined \def \arxivurl#1{\textsf{#1}}\fi
\csname PreBibitemsHook\endcsname

\bibitem[\protect\citeauthoryear{Bray et~al.}{2024}]{CancerStatistics2022}
\begin{barticle}
\bauthor{\bsnm{Bray}, \binits{F.}},
\bauthor{\bsnm{Laversanne}, \binits{M.}},
\bauthor{\bsnm{Sung}, \binits{H.}},
\bauthor{\bsnm{Ferlay}, \binits{J.}},
\bauthor{\bsnm{Siegel}, \binits{R.L.}},
\bauthor{\bsnm{Soerjomataram}, \binits{I.}},
\bauthor{\bsnm{Jemal}, \binits{A.}}:
\batitle{Global cancer statistics 2022: Globocan estimates of incidence and mortality worldwide for 36 cancers in 185 countries}.
\bjtitle{CA: A Cancer Journal for Clinicians}
\bvolume{74}(\bissue{3}),
\bfpage{229}--\blpage{263}
(\byear{2024})
\doiurl{10.3322/caac.21834}
\end{barticle}
\endbibitem

\bibitem[\protect\citeauthoryear{{World Health Organization}}{2026}]{WHOCancerFactSheet}
\begin{botherref}
\oauthor{\bsnm{{World Health Organization}}}:
Cancer.
\url{https://www.who.int/news-room/fact-sheets/detail/cancer}
(2026)
\end{botherref}
\endbibitem

\bibitem[\protect\citeauthoryear{Prince and Links}{2015}]{Prince2015medical}
\begin{bbook}
\bauthor{\bsnm{Prince}, \binits{J.L.}},
\bauthor{\bsnm{Links}, \binits{J.M.}}:
\bbtitle{Medical Imaging Signals and Systems},
\bedition{2}nd edn.
\bpublisher{Pearson},
\blocation{Upper Saddle River, NJ}
(\byear{2015})
\end{bbook}
\endbibitem

\bibitem[\protect\citeauthoryear{Lambin et~al.}{2012}]{Lambin2012radiomics}
\begin{barticle}
\bauthor{\bsnm{Lambin}, \binits{P.}},
\bauthor{\bsnm{Rios-Velazquez}, \binits{E.}},
\bauthor{\bsnm{Leijenaar}, \binits{R.}},
\bauthor{\bsnm{Carvalho}, \binits{S.}},
\bauthor{\bsnm{Stiphout}, \binits{R.G.P.M.}},
\bauthor{\bsnm{Granton}, \binits{P.}},
\bauthor{\bsnm{Zegers}, \binits{C.M.L.}},
\bauthor{\bsnm{Gillies}, \binits{R.}},
\bauthor{\bsnm{Boellard}, \binits{R.}},
\bauthor{\bsnm{Dekker}, \binits{A.}},
\bauthor{\bsnm{Aerts}, \binits{H.J.W.L.}}:
\batitle{Radiomics: Extracting more information from medical images using advanced feature analysis}.
\bjtitle{European Journal of Cancer}
\bvolume{48}(\bissue{4}),
\bfpage{441}--\blpage{446}
(\byear{2012})
\doiurl{10.1016/j.ejca.2011.11.036}
\end{barticle}
\endbibitem

\bibitem[\protect\citeauthoryear{Aerts et~al.}{2014}]{aerts2014radiomics}
\begin{barticle}
\bauthor{\bsnm{Aerts}, \binits{H.J.W.L.}},
\bauthor{\bsnm{Velazquez}, \binits{E.R.}},
\bauthor{\bsnm{Leijenaar}, \binits{R.T.H.}},
\bauthor{\bsnm{Parmar}, \binits{C.}},
\bauthor{\bsnm{Grossmann}, \binits{P.}},
\bauthor{\bsnm{Carvalho}, \binits{S.}},
\bauthor{\bsnm{Bussink}, \binits{J.}},
\bauthor{\bsnm{Monshouwer}, \binits{R.}},
\bauthor{\bsnm{Haibe-Kains}, \binits{B.}},
\bauthor{\bsnm{Rietveld}, \binits{D.}},
\bauthor{\bsnm{Hoebers}, \binits{F.}},
\bauthor{\bsnm{Rietbergen}, \binits{M.M.}},
\bauthor{\bsnm{Leemans}, \binits{C.R.}},
\bauthor{\bsnm{Dekker}, \binits{A.}},
\bauthor{\bsnm{Quackenbush}, \binits{J.}},
\bauthor{\bsnm{Gillies}, \binits{R.J.}},
\bauthor{\bsnm{Lambin}, \binits{P.}}:
\batitle{Decoding tumour phenotype by noninvasive imaging using radiomics}.
\bjtitle{Nature Communications}
\bvolume{5},
\bfpage{4006}
(\byear{2014})
\doiurl{10.1038/ncomms5006}
\end{barticle}
\endbibitem

\bibitem[\protect\citeauthoryear{LeCun et~al.}{2015}]{LeCun2015DeepLearning}
\begin{barticle}
\bauthor{\bsnm{LeCun}, \binits{Y.}},
\bauthor{\bsnm{Bengio}, \binits{Y.}},
\bauthor{\bsnm{Hinton}, \binits{G.}}:
\batitle{Deep learning}.
\bjtitle{Nature}
\bvolume{521}(\bissue{7553}),
\bfpage{436}--\blpage{444}
(\byear{2015})
\doiurl{10.1038/nature14539}
\end{barticle}
\endbibitem

\bibitem[\protect\citeauthoryear{Krizhevsky et~al.}{2012}]{Krizhevsky2012ImageNet}
\begin{bchapter}
\bauthor{\bsnm{Krizhevsky}, \binits{A.}},
\bauthor{\bsnm{Sutskever}, \binits{I.}},
\bauthor{\bsnm{Hinton}, \binits{G.E.}}:
\bctitle{Imagenet classification with deep convolutional neural networks}.
In: \bbtitle{Advances in Neural Information Processing Systems 25 (NeurIPS 2012)},
pp. \bfpage{1097}--\blpage{1105}
(\byear{2012})
\end{bchapter}
\endbibitem

\bibitem[\protect\citeauthoryear{Ren et~al.}{2015}]{Ren2015FasterRCNN}
\begin{bchapter}
\bauthor{\bsnm{Ren}, \binits{S.}},
\bauthor{\bsnm{He}, \binits{K.}},
\bauthor{\bsnm{Girshick}, \binits{R.}},
\bauthor{\bsnm{Sun}, \binits{J.}}:
\bctitle{Faster r-cnn: Towards real-time object detection with region proposal networks}.
In: \bbtitle{Advances in Neural Information Processing Systems 28 (NeurIPS 2015)},
pp. \bfpage{91}--\blpage{99}
(\byear{2015})
\end{bchapter}
\endbibitem

\bibitem[\protect\citeauthoryear{Long et~al.}{2015}]{Long2015FCN}
\begin{bchapter}
\bauthor{\bsnm{Long}, \binits{J.}},
\bauthor{\bsnm{Shelhamer}, \binits{E.}},
\bauthor{\bsnm{Darrell}, \binits{T.}}:
\bctitle{Fully convolutional networks for semantic segmentation}.
In: \bbtitle{Proceedings of the IEEE Conference on Computer Vision and Pattern Recognition (CVPR)},
pp. \bfpage{3431}--\blpage{3440}
(\byear{2015}).
\doiurl{10.1109/CVPR.2015.7298965}
\end{bchapter}
\endbibitem

\bibitem[\protect\citeauthoryear{Litjens et~al.}{2017}]{Litjens2017survey}
\begin{barticle}
\bauthor{\bsnm{Litjens}, \binits{G.}},
\bauthor{\bsnm{Kooi}, \binits{T.}},
\bauthor{\bsnm{Bejnordi}, \binits{B.E.}},
\bauthor{\bsnm{Setio}, \binits{A.A.A.}},
\bauthor{\bsnm{Ciompi}, \binits{F.}},
\bauthor{\bsnm{Ghafoorian}, \binits{M.}},
\bauthor{\bsnm{Laak}, \binits{J.A.W.M.}},
\bauthor{\bsnm{Ginneken}, \binits{B.}},
\bauthor{\bsnm{S{\'a}nchez}, \binits{C.I.}}:
\batitle{A survey on deep learning in medical image analysis}.
\bjtitle{Medical Image Analysis}
\bvolume{42},
\bfpage{60}--\blpage{88}
(\byear{2017})
\doiurl{10.1016/j.media.2017.07.005}
\end{barticle}
\endbibitem

\bibitem[\protect\citeauthoryear{Isensee et~al.}{2021}]{Isensee2021nnUNet}
\begin{barticle}
\bauthor{\bsnm{Isensee}, \binits{F.}},
\bauthor{\bsnm{Jaeger}, \binits{P.F.}},
\bauthor{\bsnm{Kohl}, \binits{S.A.A.}},
\bauthor{\bsnm{Petersen}, \binits{J.}},
\bauthor{\bsnm{Maier-Hein}, \binits{K.H.}}:
\batitle{nnu-net: A self-configuring method for deep learning-based biomedical image segmentation}.
\bjtitle{Nature Methods}
\bvolume{18},
\bfpage{203}--\blpage{211}
(\byear{2021})
\end{barticle}
\endbibitem

\bibitem[\protect\citeauthoryear{Hesamian et~al.}{2019}]{Hesamian2019DeepLearning}
\begin{barticle}
\bauthor{\bsnm{Hesamian}, \binits{M.H.}},
\bauthor{\bsnm{Jia}, \binits{W.}},
\bauthor{\bsnm{He}, \binits{X.}},
\bauthor{\bsnm{Kennedy}, \binits{P.}}:
\batitle{Deep learning techniques for medical image segmentation: Achievements and challenges}.
\bjtitle{Computerized Medical Imaging and Graphics}
\bvolume{65},
\bfpage{69}--\blpage{84}
(\byear{2019})
\end{barticle}
\endbibitem

\bibitem[\protect\citeauthoryear{Wang et~al.}{2022}]{wang2022unseendomainsurvey}
\begin{botherref}
\oauthor{\bsnm{Wang}, \binits{J.}},
\oauthor{\bsnm{Lan}, \binits{C.}},
\oauthor{\bsnm{Liu}, \binits{C.}},
\oauthor{\bsnm{Ouyang}, \binits{Y.}},
\oauthor{\bsnm{Qin}, \binits{T.}},
\oauthor{\bsnm{Lu}, \binits{W.}},
\oauthor{\bsnm{Chen}, \binits{Y.}},
\oauthor{\bsnm{Zeng}, \binits{W.}},
\oauthor{\bsnm{Yu}, \binits{P.S.}}:
Generalizing to Unseen Domains: A Survey on Domain Generalization
(2022).
\url{https://arxiv.org/abs/2103.03097}
\end{botherref}
\endbibitem

\bibitem[\protect\citeauthoryear{Zech et~al.}{2018}]{Zech2018PLoSMed}
\begin{barticle}
\bauthor{\bsnm{Zech}, \binits{J.R.}},
\bauthor{\bsnm{Badgeley}, \binits{M.A.}},
\bauthor{\bsnm{Liu}, \binits{M.}}, \betal:
\batitle{Variable generalization performance of a deep learning model to detect pneumonia in chest radiographs}.
\bjtitle{PLoS Medicine}
\bvolume{15}(\bissue{11}),
\bfpage{1002683}
(\byear{2018})
\end{barticle}
\endbibitem

\bibitem[\protect\citeauthoryear{Wang et~al.}{2019}]{Wang2019NatureComm}
\begin{botherref}
\oauthor{\bsnm{Wang}, \binits{G.}}, et al.:
Interactive medical image segmentation using deep learning with image-specific fine tuning.
Nature Communications
\textbf{10}
(2019)
\end{botherref}
\endbibitem

\bibitem[\protect\citeauthoryear{Wang et~al.}{2021}]{Wang2021NatureCommAnnot}
\begin{botherref}
\oauthor{\bsnm{Wang}, \binits{G.}}, et al.:
Annotation-efficient learning for medical image analysis.
Nature Communications
\textbf{12}
(2021)
\end{botherref}
\endbibitem

\bibitem[\protect\citeauthoryear{Sch{\"a}fer et~al.}{2024}]{Schaffer2024DataScarcity}
\begin{barticle}
\bauthor{\bsnm{Sch{\"a}fer}, \binits{R.}}, \betal:
\batitle{Overcoming data scarcity in biomedical imaging with a foundation model trained on an open large-scale dataset}.
\bjtitle{Nature Machine Intelligence}
(\byear{2024})
\doiurl{10.1038/s43588-024-00662-z}
\end{barticle}
\endbibitem

\bibitem[\protect\citeauthoryear{Yan et~al.}{2018}]{Yan2018DeepLesion}
\begin{barticle}
\bauthor{\bsnm{Yan}, \binits{K.}},
\bauthor{\bsnm{Wang}, \binits{X.}},
\bauthor{\bsnm{Lu}, \binits{L.}},
\bauthor{\bsnm{Summers}, \binits{R.M.}}:
\batitle{Deeplesion: Automated mining of large-scale lesion annotations and universal lesion detection with deep learning}.
\bjtitle{Journal of Medical Imaging}
\bvolume{5}(\bissue{3}),
\bfpage{036501}
(\byear{2018})
\end{barticle}
\endbibitem

\bibitem[\protect\citeauthoryear{Maier-Hein et~al.}{2019}]{MaierHein2018MedIA}
\begin{barticle}
\bauthor{\bsnm{Maier-Hein}, \binits{L.}}, \betal:
\batitle{Why rankings of biomedical image analysis competitions should be interpreted with care}.
\bjtitle{Medical Image Analysis}
\bvolume{52},
\bfpage{1}--\blpage{17}
(\byear{2019})
\end{barticle}
\endbibitem

\bibitem[\protect\citeauthoryear{Institute}{2017}]{NCI2017NLST}
\begin{botherref}
\oauthor{\bsnm{Institute}, \binits{N.C.}}:
National Lung Screening Trial (NLST).
\url{https://cdas.cancer.gov/nlst/}.
Cancer Data Access System (CDAS), accessed 2026-03-07
(2017)
\end{botherref}
\endbibitem

\bibitem[\protect\citeauthoryear{Hamamci et~al.}{2026}]{Hamamci2026CT-RATE}
\begin{barticle}
\bauthor{\bsnm{Hamamci}, \binits{I.E.}},
\bauthor{\bsnm{Er}, \binits{S.}},
\bauthor{\bsnm{Wang}, \binits{C.}},
\bauthor{\bsnm{Almas}, \binits{F.}},
\bauthor{\bsnm{Simsek}, \binits{A.G.}},
\bauthor{\bsnm{Esirgun}, \binits{S.N.}},
\bauthor{\bsnm{Dogan}, \binits{I.}},
\bauthor{\bsnm{Durugol}, \binits{O.F.}},
\bauthor{\bsnm{Hou}, \binits{B.}},
\bauthor{\bsnm{Shit}, \binits{S.}},
\bauthor{\bsnm{Dai}, \binits{W.}},
\bauthor{\bsnm{Xu}, \binits{M.}},
\bauthor{\bsnm{Reynaud}, \binits{H.}},
\bauthor{\bsnm{Dasdelen}, \binits{M.F.}},
\bauthor{\bsnm{Wittmann}, \binits{B.}},
\bauthor{\bsnm{Amiranashvili}, \binits{T.}},
\bauthor{\bsnm{Simsar}, \binits{E.}},
\bauthor{\bsnm{Simsar}, \binits{M.}},
\bauthor{\bsnm{Erdemir}, \binits{E.B.}},
\bauthor{\bsnm{Alanbay}, \binits{A.}},
\bauthor{\bsnm{Sekuboyina}, \binits{A.}},
\bauthor{\bsnm{Lafci}, \binits{B.}},
\bauthor{\bsnm{Kaplan}, \binits{A.}},
\bauthor{\bsnm{Lu}, \binits{Z.}},
\bauthor{\bsnm{Polacin}, \binits{M.}},
\bauthor{\bsnm{Kainz}, \binits{B.}},
\bauthor{\bsnm{Bluethgen}, \binits{C.}},
\bauthor{\bsnm{Batmanghelich}, \binits{K.}},
\bauthor{\bsnm{Ozdemir}, \binits{M.K.}},
\bauthor{\bsnm{Menze}, \binits{B.}}:
\batitle{Generalist foundation models from a multimodal dataset for 3d computed tomography}.
\bjtitle{Nature Biomedical Engineering}
(\byear{2026})
\doiurl{10.1038/s41551-025-01599-y}
\end{barticle}
\endbibitem

\bibitem[\protect\citeauthoryear{Isensee et~al.}{2024}]{nnInteractive2024}
\begin{botherref}
\oauthor{\bsnm{Isensee}, \binits{F.}}, et al.:
nnInteractive: Promptable 3D medical image segmentation.
arXiv preprint
(2024).
\url{https://arxiv.org/abs/2503.08373}
\end{botherref}
\endbibitem

\bibitem[\protect\citeauthoryear{Ma et~al.}{2025}]{MedSAM2_2024}
\begin{botherref}
\oauthor{\bsnm{Ma}, \binits{J.}},
\oauthor{\bsnm{Yang}, \binits{Z.}},
\oauthor{\bsnm{Kim}, \binits{S.}},
\oauthor{\bsnm{Chen}, \binits{B.}},
\oauthor{\bsnm{Baharoon}, \binits{M.}},
\oauthor{\bsnm{Fallahpour}, \binits{A.}},
\oauthor{\bsnm{Asakereh}, \binits{R.}},
\oauthor{\bsnm{Lyu}, \binits{H.}},
\oauthor{\bsnm{Wang}, \binits{B.}}:
MedSAM2: Segment Anything in 3D Medical Images and Videos
(2025).
\url{https://arxiv.org/abs/2504.03600}
\end{botherref}
\endbibitem

\bibitem[\protect\citeauthoryear{Cabezas et~al.}{2011}]{Cabezas2011AtlasReview}
\begin{barticle}
\bauthor{\bsnm{Cabezas}, \binits{M.}},
\bauthor{\bsnm{Oliver}, \binits{A.}},
\bauthor{\bsnm{Lladó}, \binits{X.}},
\bauthor{\bsnm{Freixenet}, \binits{J.}},
\bauthor{\bsnm{Bach~Cuadra}, \binits{M.}}:
\batitle{A review of atlas-based segmentation for magnetic resonance brain images}.
\bjtitle{Computer Methods and Programs in Biomedicine}
\bvolume{104}(\bissue{3}),
\bfpage{158}--\blpage{177}
(\byear{2011})
\doiurl{10.1016/j.cmpb.2011.07.015}
\end{barticle}
\endbibitem

\bibitem[\protect\citeauthoryear{Iglesias and Sabuncu}{2015}]{Iglesias2015MultiAtlasSurvey}
\begin{barticle}
\bauthor{\bsnm{Iglesias}, \binits{J.E.}},
\bauthor{\bsnm{Sabuncu}, \binits{M.R.}}:
\batitle{Multi-atlas segmentation of biomedical images: A survey}.
\bjtitle{Medical Image Analysis}
\bvolume{24}(\bissue{1}),
\bfpage{205}--\blpage{219}
(\byear{2015})
\doiurl{10.1016/j.media.2015.06.012}
\end{barticle}
\endbibitem

\bibitem[\protect\citeauthoryear{Ronneberger et~al.}{2015}]{ronneberger2015unet}
\begin{botherref}
\oauthor{\bsnm{Ronneberger}, \binits{O.}},
\oauthor{\bsnm{Fischer}, \binits{P.}},
\oauthor{\bsnm{Brox}, \binits{T.}}:
U-Net: Convolutional Networks for Biomedical Image Segmentation
(2015).
\url{https://arxiv.org/abs/1505.04597}
\end{botherref}
\endbibitem

\bibitem[\protect\citeauthoryear{Cicek et~al.}{2016}]{cicek20163dunet}
\begin{botherref}
\oauthor{\bsnm{Cicek}, \binits{O.}},
\oauthor{\bsnm{Abdulkadir}, \binits{A.}},
\oauthor{\bsnm{Lienkamp}, \binits{S.S.}},
\oauthor{\bsnm{Brox}, \binits{T.}},
\oauthor{\bsnm{Ronneberger}, \binits{O.}}:
3D U-Net: Learning Dense Volumetric Segmentation from Sparse Annotation
(2016).
\url{https://arxiv.org/abs/1606.06650}
\end{botherref}
\endbibitem

\bibitem[\protect\citeauthoryear{Guan and Liu}{2022}]{Guan2022}
\begin{barticle}
\bauthor{\bsnm{Guan}, \binits{H.}},
\bauthor{\bsnm{Liu}, \binits{M.}}:
\batitle{Domain adaptation for medical image analysis: A survey}.
\bjtitle{IEEE Transactions on Biomedical Engineering}
\bvolume{69}(\bissue{3}),
\bfpage{1173}--\blpage{1185}
(\byear{2022})
\doiurl{10.1109/tbme.2021.3117407}
\end{barticle}
\endbibitem

\bibitem[\protect\citeauthoryear{Tajbakhsh et~al.}{2021}]{Tajbakhsh2021AnnotationEfficient}
\begin{barticle}
\bauthor{\bsnm{Tajbakhsh}, \binits{N.}},
\bauthor{\bsnm{Roth}, \binits{H.R.}},
\bauthor{\bsnm{Terzopoulos}, \binits{D.}},
\bauthor{\bsnm{Liang}, \binits{J.}},
\bauthor{\bsnm{Raj}, \binits{A.}},
\bauthor{\bsnm{Ayed}, \binits{I.B.}},
\bauthor{\bsnm{Amini}, \binits{A.A.}}:
\batitle{Guest editorial: Annotation-efficient deep learning: The holy grail of medical imaging}.
\bjtitle{IEEE Transactions on Medical Imaging}
\bvolume{40}(\bissue{10}),
\bfpage{2526}--\blpage{2533}
(\byear{2021})
\doiurl{10.1109/TMI.2021.3089292}
\end{barticle}
\endbibitem

\bibitem[\protect\citeauthoryear{Marinov et~al.}{2024}]{marinov2024interactivesegreview}
\begin{botherref}
\oauthor{\bsnm{Marinov}, \binits{Z.}},
\oauthor{\bsnm{Jäger}, \binits{P.F.}},
\oauthor{\bsnm{Egger}, \binits{J.}},
\oauthor{\bsnm{Kleesiek}, \binits{J.}},
\oauthor{\bsnm{Stiefelhagen}, \binits{R.}}:
Deep Interactive Segmentation of Medical Images: A Systematic Review and Taxonomy
(2024).
\url{https://arxiv.org/abs/2311.13964}
\end{botherref}
\endbibitem

\bibitem[\protect\citeauthoryear{Wang et~al.}{2019}]{Wang_2019Deepinteractive}
\begin{barticle}
\bauthor{\bsnm{Wang}, \binits{G.}},
\bauthor{\bsnm{Zuluaga}, \binits{M.A.}},
\bauthor{\bsnm{Li}, \binits{W.}},
\bauthor{\bsnm{Pratt}, \binits{R.}},
\bauthor{\bsnm{Patel}, \binits{P.A.}},
\bauthor{\bsnm{Aertsen}, \binits{M.}},
\bauthor{\bsnm{Doel}, \binits{T.}},
\bauthor{\bsnm{David}, \binits{A.L.}},
\bauthor{\bsnm{Deprest}, \binits{J.}},
\bauthor{\bsnm{Ourselin}, \binits{S.}},
\bauthor{\bsnm{Vercauteren}, \binits{T.}}:
\batitle{Deepigeos: A deep interactive geodesic framework for medical image segmentation}.
\bjtitle{IEEE Transactions on Pattern Analysis and Machine Intelligence}
\bvolume{41}(\bissue{7}),
\bfpage{1559}--\blpage{1572}
(\byear{2019})
\doiurl{10.1109/tpami.2018.2840695}
\end{barticle}
\endbibitem

\bibitem[\protect\citeauthoryear{Kirillov et~al.}{2023}]{kirillov2023SAM}
\begin{botherref}
\oauthor{\bsnm{Kirillov}, \binits{A.}},
\oauthor{\bsnm{Mintun}, \binits{E.}},
\oauthor{\bsnm{Ravi}, \binits{N.}},
\oauthor{\bsnm{Mao}, \binits{H.}},
\oauthor{\bsnm{Rolland}, \binits{C.}},
\oauthor{\bsnm{Gustafson}, \binits{L.}},
\oauthor{\bsnm{Xiao}, \binits{T.}},
\oauthor{\bsnm{Whitehead}, \binits{S.}},
\oauthor{\bsnm{Berg}, \binits{A.C.}},
\oauthor{\bsnm{Lo}, \binits{W.-Y.}},
\oauthor{\bsnm{Dollár}, \binits{P.}},
\oauthor{\bsnm{Girshick}, \binits{R.}}:
Segment Anything
(2023).
\url{https://arxiv.org/abs/2304.02643}
\end{botherref}
\endbibitem

\bibitem[\protect\citeauthoryear{Ma et~al.}{2024}]{Ma_2024MedSAM}
\begin{botherref}
\oauthor{\bsnm{Ma}, \binits{J.}},
\oauthor{\bsnm{He}, \binits{Y.}},
\oauthor{\bsnm{Li}, \binits{F.}},
\oauthor{\bsnm{Han}, \binits{L.}},
\oauthor{\bsnm{You}, \binits{C.}},
\oauthor{\bsnm{Wang}, \binits{B.}}:
Segment anything in medical images.
Nature Communications
\textbf{15}(1)
(2024)
\doiurl{10.1038/s41467-024-44824-z}
\end{botherref}
\endbibitem

\bibitem[\protect\citeauthoryear{Chen et~al.}{2025}]{chen2025scaling}
\begin{botherref}
\oauthor{\bsnm{Chen}, \binits{Q.}},
\oauthor{\bsnm{Zhou}, \binits{X.}},
\oauthor{\bsnm{Liu}, \binits{C.}},
\oauthor{\bsnm{Chen}, \binits{H.}},
\oauthor{\bsnm{Li}, \binits{W.}},
\oauthor{\bsnm{Jiang}, \binits{Z.}},
\oauthor{\bsnm{Huang}, \binits{Z.}},
\oauthor{\bsnm{Zhao}, \binits{Y.}},
\oauthor{\bsnm{Yu}, \binits{D.}},
\oauthor{\bsnm{He}, \binits{J.}},
\oauthor{\bsnm{Zheng}, \binits{Y.}},
\oauthor{\bsnm{Shao}, \binits{L.}},
\oauthor{\bsnm{Yuille}, \binits{A.}},
\oauthor{\bsnm{Zhou}, \binits{Z.}}:
Scaling Tumor Segmentation: Best Lessons from Real and Synthetic Data
(2025).
\url{https://arxiv.org/abs/2510.14831}
\end{botherref}
\endbibitem

\bibitem[\protect\citeauthoryear{Bilic et~al.}{2023}]{Bilic2023LiTS}
\begin{barticle}
\bauthor{\bsnm{Bilic}, \binits{P.}},
\bauthor{\bsnm{Christ}, \binits{P.}},
\bauthor{\bsnm{Li}, \binits{H.B.}},
\bauthor{\bsnm{Vorontsov}, \binits{E.}}, \betal:
\batitle{The liver tumor segmentation benchmark (lits)}.
\bjtitle{Medical Image Analysis}
\bvolume{84},
\bfpage{102680}
(\byear{2023})
\doiurl{10.1016/j.media.2022.102680}
\end{barticle}
\endbibitem

\bibitem[\protect\citeauthoryear{Antonelli et~al.}{2022}]{Antonelli2022MSD}
\begin{barticle}
\bauthor{\bsnm{Antonelli}, \binits{M.}},
\bauthor{\bsnm{Reinke}, \binits{A.}},
\bauthor{\bsnm{Bakas}, \binits{S.}}, \betal:
\batitle{The medical segmentation decathlon}.
\bjtitle{Nature Communications}
\bvolume{13},
\bfpage{4128}
(\byear{2022})
\doiurl{10.1038/s41467-022-30695-9}
\end{barticle}
\endbibitem

\bibitem[\protect\citeauthoryear{Simpson et~al.}{2024}]{Simpson2024CRLM}
\begin{barticle}
\bauthor{\bsnm{Simpson}, \binits{A.L.}},
\bauthor{\bsnm{Peoples}, \binits{J.}},
\bauthor{\bsnm{Creasy}, \binits{J.M.}}, \betal:
\batitle{Preoperative ct and survival data for patients undergoing resection of colorectal liver metastases}.
\bjtitle{Scientific Data}
\bvolume{11},
\bfpage{172}
(\byear{2024})
\doiurl{10.1038/s41597-024-02981-2}
\end{barticle}
\endbibitem

\bibitem[\protect\citeauthoryear{Moawad et~al.}{2023}]{Moawad2023HCCTACESeg}
\begin{barticle}
\bauthor{\bsnm{Moawad}, \binits{A.W.}},
\bauthor{\bsnm{Morshid}, \binits{A.}},
\bauthor{\bsnm{Khalaf}, \binits{A.M.}}, \betal:
\batitle{Multimodality annotated hepatocellular carcinoma data set including pre- and post-tace with imaging segmentation}.
\bjtitle{Scientific Data}
\bvolume{10},
\bfpage{33}
(\byear{2023})
\doiurl{10.1038/s41597-023-01928-3}
\end{barticle}
\endbibitem

\bibitem[\protect\citeauthoryear{Bereska et~al.}{2024}]{Bereska2024COALA}
\begin{botherref}
\oauthor{\bsnm{Bereska}, \binits{J.I.}}, et al.:
Development and external evaluation of a self-learning auto-segmentation model for colorectal cancer liver metastases assessment (coala).
Insights into Imaging
(2024)
\end{botherref}
\endbibitem

\bibitem[\protect\citeauthoryear{Li et~al.}{2024}]{Li2024QUBIQ}
\begin{barticle}
\bauthor{\bsnm{Li}, \binits{H.B.}}, \betal:
\batitle{Qubiq: Uncertainty quantification for biomedical image segmentation challenge}.
\bjtitle{arXiv preprint arXiv:2405.18435}
(\byear{2024})
\doiurl{10.48550/arXiv.2405.18435}
\end{barticle}
\endbibitem

\bibitem[\protect\citeauthoryear{Li et~al.}{2025}]{Li2025PanTS}
\begin{barticle}
\bauthor{\bsnm{Li}, \binits{W.}},
\bauthor{\bsnm{Zhou}, \binits{X.}},
\bauthor{\bsnm{Chen}, \binits{Q.}},
\bauthor{\bsnm{Lin}, \binits{T.}},
\bauthor{\bsnm{Bassi}, \binits{P.R.A.S.}},
\bauthor{\bsnm{Plotka}, \binits{S.}},
\bauthor{\bsnm{Cwikla}, \binits{J.B.}},
\bauthor{\bsnm{Chen}, \binits{X.}},
\bauthor{\bsnm{Ye}, \binits{C.}},
\bauthor{\bsnm{Zhu}, \binits{Z.}},
\bauthor{\bsnm{Ding}, \binits{K.}},
\bauthor{\bsnm{Li}, \binits{H.}},
\bauthor{\bsnm{Wang}, \binits{K.}},
\bauthor{\bsnm{Yang}, \binits{Y.}},
\bauthor{\bsnm{Tang}, \binits{Y.}},
\bauthor{\bsnm{Xu}, \binits{D.}},
\bauthor{\bsnm{Yuille}, \binits{A.L.}},
\bauthor{\bsnm{Zhou}, \binits{Z.}},
\bauthor{\bsnm{al.}}:
\batitle{Pants: The pancreatic tumor segmentation dataset}.
\bjtitle{arXiv preprint arXiv:2507.01291}
(\byear{2025})
\doiurl{10.48550/arXiv.2507.01291}
\end{barticle}
\endbibitem

\bibitem[\protect\citeauthoryear{Nicholas et~al.}{2023}]{heller2023kits21}
\begin{botherref}
\oauthor{\bsnm{Nicholas}, \binits{H.}},
\oauthor{\bsnm{Fabian}, \binits{I.}},
\oauthor{\bsnm{al.}}:
The KiTS21 Challenge: Automatic segmentation of kidneys, renal tumors, and renal cysts in corticomedullary-phase CT
(2023)
\end{botherref}
\endbibitem

\end{thebibliography}

\end{document}